\documentclass[11pt]{article}

\usepackage[preprint]{acl}
\usepackage{times}
\usepackage{latexsym}
\usepackage[T1]{fontenc}
\usepackage[utf8]{inputenc}
\usepackage{microtype}
\usepackage{inconsolata}
\usepackage{graphicx}
\usepackage{booktabs}
\usepackage{amsmath,amssymb,amsthm}
\usepackage{algorithm}
\usepackage{algpseudocode}
\usepackage{tikz}
\usepackage{fontawesome5}
\usetikzlibrary{arrows.meta,positioning,fit}

\newtheorem{proposition}{Proposition}
\newcommand{\method}{\textsc{Cair}}
\newcommand{\risk}{\mathcal{R}}

\newcommand{\ci}[3]{\begin{tabular}[t]{@{}c@{}}#1\\[-1pt]{\scriptsize\color{gray}[#2, #3]}\end{tabular}}

\title{Counterexample-Aware Influence Routing for Budgeted LLM Reasoning}

\author{
Yi Zhang$^{1}$,
Qiang Song$^{1}$,
Cheying Li$^{2}$,
Rui Xu$^{3}$,
Lele Zhao$^{2}$,
Jie Wang$^{1}$\\
$^{1}$School of Computer Science and Technology, Beijing Institute of Technology\\
$^{2}$School of Computer Science and Engineering, Central South University\\
$^{3}$School of Information Science and Engineering, Sun Yat-sen University
}

\begin{document}
\maketitle

\begin{abstract}
Test-time reasoning methods usually spend additional computation by sampling more complete solutions or repeatedly rewriting an entire chain of thought.
This allocation is wasteful when a small number of intermediate claims dominate the final answer.
We introduce \method, a test-time algorithm that represents a draft solution as a directed acyclic claim graph, estimates both the probability that each claim is wrong and its downstream influence, and routes a limited verification budget toward claims with the largest expected error reduction per token.
Instead of asking a model whether a step ``looks correct,'' \method{} generates a targeted counterexample probe.
A failed claim triggers local rollback and regeneration of only its dependent subgraph; a surviving claim receives a Bayesian confidence update.
We show that the idealized budget-allocation objective is monotone submodular, giving greedy routing a $(1-1/e)$ approximation under uniform probe costs.
A model-free simulation over 20,000 latent-fault graphs supports the mechanism: \method{} recovers 17.4\% of initially incorrect output mass, compared with 14.8\% for influence-only routing and 12.4\% for uncertainty-only routing.
Without training, \method{} reaches 76.4\% macro-average accuracy with Qwen2.5-14B-Instruct on four reasoning benchmarks, 0.5 points above Graph of Verification while generating 14\% fewer tokens, and the gain is consistent across model scales.
\end{abstract}

\section{Introduction}

Large language models (LLMs) benefit from producing intermediate reasoning before an answer \citep{wei2022chain}, but a longer trace is not automatically a better use of inference compute.
Self-consistency samples many complete traces \citep{wang2023selfconsistency}; tree and graph search expand alternative states \citep{yao2023tree,hao2023reasoning,besta2024graph}; iterative refinement revisits a full response \citep{madaan2023selfrefine,shinn2023reflexion}.
All can spend substantial tokens on portions of a solution that neither contain an error nor materially affect the answer.

The central question of this paper is therefore an allocation problem:
\emph{given a fixed test-time budget, which intermediate claim should the model challenge next?}
Two signals are individually insufficient.
Uncertainty alone prioritizes dubious but irrelevant side claims.
Graph centrality alone prioritizes foundational claims even when they are almost certainly correct.
An efficient policy should combine the probability of error, the amount of downstream computation exposed to that error, the expected informativeness of a check, and its token cost.

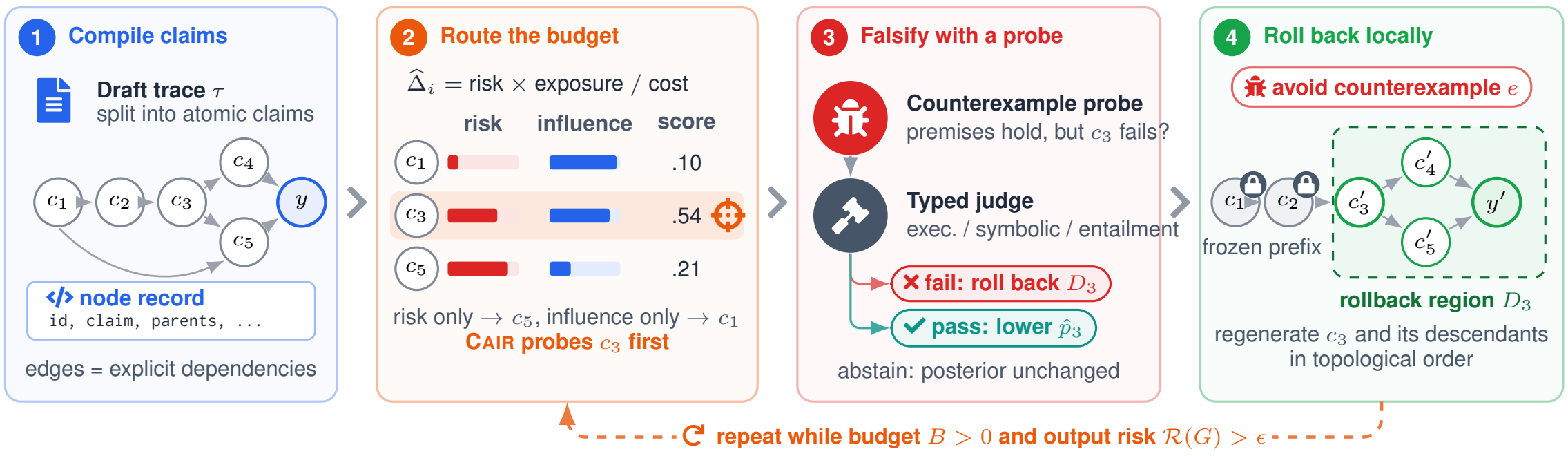
\begin{figure*}[t]
\centering
\resizebox{0.98\textwidth}{!}{
\definecolor{cBlue}{HTML}{2563EB}
\definecolor{cSlate}{HTML}{475569}
\definecolor{cRed}{HTML}{DC2626}
\definecolor{cOrange}{HTML}{EA580C}
\definecolor{cGreen}{HTML}{16A34A}
\definecolor{cTeal}{HTML}{0D9488}
\definecolor{cInk}{HTML}{1E293B}
\def\ftiny{\fontsize{7}{8}\selectfont}
\begin{tikzpicture}[
  font=\sffamily\scriptsize,
  >=Latex,
  panel/.style={rounded corners=5pt, line width=0.7pt},
  badge/.style={circle, fill=#1, text=white, inner sep=0pt,
    minimum size=4.2mm, font=\sffamily\scriptsize\bfseries},
  ptitle/.style={anchor=west, text=#1, font=\sffamily\scriptsize\bfseries},
  bigicon/.style={circle, fill=#1, text=white, inner sep=0pt,
    minimum size=8.4mm, font=\large},
  card/.style={rounded corners=2.5pt, draw=#1, fill=white, line width=0.6pt},
  cnode/.style={circle, draw=cSlate!70, fill=white, line width=0.7pt,
    minimum size=5.4mm, inner sep=0pt, font=\sffamily\ftiny},
  edge/.style={->, line width=0.6pt, draw=cSlate!55,
    shorten >=0.5pt, shorten <=0.5pt},
  status/.style={circle, fill=#1, text=white, inner sep=0pt,
    minimum size=3mm, font=\tiny},
  note/.style={text=cSlate, font=\sffamily\ftiny, align=center},
  chip/.style={rounded corners=6pt, line width=0.7pt, inner xsep=4pt,
    inner ysep=2.5pt, font=\sffamily\ftiny\bfseries},
]
\def\H{4.45}

\draw[panel, draw=cBlue!35,   fill=cBlue!3]   (0,0)     rectangle (3.75,-\H);
\draw[panel, draw=cOrange!40, fill=cOrange!3] (4.2,0)   rectangle (8.5,-\H);
\draw[panel, draw=cRed!35,    fill=cRed!3]    (8.95,0)  rectangle (13.05,-\H);
\draw[panel, draw=cGreen!40,  fill=cGreen!3]  (13.5,0)  rectangle (17.6,-\H);

\node[badge=cBlue]     at (0.36,-0.34)  {1};
\node[ptitle=cBlue]    at (0.58,-0.34)  {Compile claims};
\node[badge=cOrange]   at (4.56,-0.34)  {2};
\node[ptitle=cOrange]  at (4.78,-0.34)  {Route the budget};
\node[badge=cRed]      at (9.31,-0.34)  {3};
\node[ptitle=cRed]     at (9.53,-0.34)  {Falsify with a probe};
\node[badge=cGreen]    at (13.86,-0.34) {4};
\node[ptitle=cGreen]   at (14.08,-0.34) {Roll back locally};

\foreach \x in {3.975, 8.725, 13.275}
  \node[text=cSlate!60, font=\large] at (\x,-2.2) {\faChevronRight};

\node[text=cBlue, font=\Large] (doc) at (0.55,-1.05) {\faIcon{file-alt}};
\node[anchor=west, align=left, text=cInk] at (0.9,-0.93)
  {\textbf{Draft trace} $\tau$};
\node[anchor=west, note, align=left] at (0.9,-1.22)
  {split into atomic claims};

\foreach \n/\x/\y in {1/0.6/-2.2, 2/1.3/-2.2, 3/2.0/-2.2,
                      4/2.7/-1.75, 5/2.7/-2.65, 6/3.35/-2.2}
  \coordinate (a\n) at (\x,\y);
\node[cnode] (a1n) at (a1) {$c_1$};
\node[cnode] (a2n) at (a2) {$c_2$};
\node[cnode] (a3n) at (a3) {$c_3$};
\node[cnode] (a4n) at (a4) {$c_4$};
\node[cnode] (a5n) at (a5) {$c_5$};
\node[cnode, draw=cBlue, fill=cBlue!10, line width=1pt] (a6n) at (a6) {$y$};
\draw[edge] (a1n) -- (a2n);
\draw[edge] (a2n) -- (a3n);
\draw[edge] (a3n) -- (a4n);
\draw[edge] (a3n) -- (a5n);
\draw[edge] (a4n) -- (a6n);
\draw[edge] (a5n) -- (a6n);
\draw[edge, bend right=35] (a1n.south) to (a5n.south west);

\draw[card=cBlue!45] (0.25,-3.1) rectangle (3.5,-3.75);
\node[anchor=west, text=cBlue, font=\sffamily\ftiny\bfseries]
  at (0.33,-3.27) {\faCode\ node record};
\node[anchor=west, font=\ttfamily\tiny, text=cInk]
  at (0.36,-3.55) {id, claim, parents, ...};
\node[note] at (1.875,-4.1) {edges = explicit dependencies};

\node[anchor=west, text=cInk] at (4.4,-0.85)
  {$\widehat\Delta_i=$ risk $\times$ exposure $/$ cost};

\node[note, font=\sffamily\ftiny\bfseries] at (5.4,-1.3)
  {risk};
\node[note, font=\sffamily\ftiny\bfseries] at (6.55,-1.3)
  {influence};
\node[note, font=\sffamily\ftiny\bfseries] at (7.7,-1.3)
  {score};

\fill[cOrange!14, rounded corners=3pt] (4.35,-2.08) rectangle (8.35,-2.62);
\foreach \lab/\y/\p/\inf/\sc in {c_1/-1.75/0.15/0.95/.10,
                                 c_3/-2.35/0.70/0.85/.54,
                                 c_5/-2.95/0.85/0.30/.21} {
  \node[cnode, minimum size=4.8mm] at (4.65,\y) {$\lab$};
  \fill[cRed!12, rounded corners=1pt] (5.0,\y-0.08) rectangle (5.8,\y+0.08);
  \fill[cRed, rounded corners=1pt] (5.0,\y-0.08) rectangle (5.0+0.8*\p,\y+0.08);
  \fill[cBlue!12, rounded corners=1pt] (6.15,\y-0.08) rectangle (6.95,\y+0.08);
  \fill[cBlue, rounded corners=1pt] (6.15,\y-0.08) rectangle (6.15+0.8*\inf,\y+0.08);
  \node[text=cInk, font=\sffamily\ftiny] at (7.7,\y) {\sc};
}
\node[text=cOrange, font=\normalsize] at (8.17,-2.35) {\faCrosshairs};

\node[note] at (6.35,-3.65)
  {risk only $\rightarrow c_5$, influence only $\rightarrow c_1$\\
   \textbf{\textcolor{cOrange}{\method{} probes $c_3$ first}}};

\node[bigicon=cRed] (probe) at (9.55,-1.25) {\faBug};
\node[anchor=west, align=left, text=cInk] at (10.05,-1.1)
  {\textbf{Counterexample probe}};
\node[anchor=west, note, align=left] at (10.05,-1.42)
  {premises hold, but $c_3$ fails?};

\node[bigicon=cSlate] (judge) at (9.55,-2.35) {\faGavel};
\node[anchor=west, align=left, text=cInk] at (10.05,-2.2)
  {\textbf{Typed judge}};
\node[anchor=west, note, align=left] at (10.05,-2.52)
  {exec.\ / symbolic / entailment};
\draw[->, line width=0.8pt, draw=cSlate!60] (probe) -- (judge);

\node[chip, anchor=west, draw=cRed, fill=cRed!8, text=cRed] (fail)
  at (10.0,-3.12) {\faTimes\ fail: roll back $D_3$};
\node[chip, anchor=west, draw=cTeal, fill=cTeal!8, text=cTeal] (pass)
  at (10.0,-3.62) {\faCheck\ pass: lower $\hat p_3$};
\draw[->, line width=0.7pt, draw=cRed!70, rounded corners=3pt]
  (judge.south) |- (fail.west);
\draw[->, line width=0.7pt, draw=cTeal!80, rounded corners=3pt]
  (judge.south) |- (pass.west);
\node[note] at (11.0,-4.12) {abstain: posterior unchanged};

\fill[cGreen!8, rounded corners=4pt] (15.0,-1.35) rectangle (17.4,-3.05);
\draw[cGreen!70!black, dashed, rounded corners=4pt, line width=0.7pt]
  (15.0,-1.35) rectangle (17.4,-3.05);
\node[anchor=north east, text=cGreen!70!black, font=\sffamily\ftiny\bfseries]
  at (17.4,-3.07) {rollback region $D_3$};

\foreach \n/\x/\y in {1/13.9/-2.2, 2/14.5/-2.2, 3/15.3/-2.2,
                      4/16.05/-1.75, 5/16.05/-2.65, 6/16.85/-2.2}
  \coordinate (b\n) at (\x,\y);
\node[cnode, fill=cSlate!8] (b1n) at (b1) {$c_1$};
\node[cnode, fill=cSlate!8] (b2n) at (b2) {$c_2$};
\node[cnode, draw=cGreen, line width=1pt] (b3n) at (b3) {$c_3'$};
\node[cnode, draw=cGreen] (b4n) at (b4) {$c_4'$};
\node[cnode, draw=cGreen] (b5n) at (b5) {$c_5'$};
\node[cnode, draw=cGreen, fill=cGreen!12, line width=1pt] (b6n) at (b6) {$y'$};
\node[status=cSlate] at (b1n.north east) {\faLock};
\node[status=cSlate] at (b2n.north east) {\faLock};
\draw[edge] (b1n) -- (b2n);
\draw[edge] (b2n) -- (b3n);
\draw[edge] (b3n) -- (b4n);
\draw[edge] (b3n) -- (b5n);
\draw[edge] (b4n) -- (b6n);
\draw[edge] (b5n) -- (b6n);
\node[note] at (14.2,-2.72) {frozen prefix};

\node[chip, draw=cRed!70, fill=white, text=cRed] at (15.55,-0.9)
  {\faBug\ avoid counterexample $e$};

\node[note] at (15.55,-3.85)
  {regenerate $c_3$ and its descendants\\in topological order};

\draw[->, line width=1pt, draw=cOrange!80, dashed, rounded corners=6pt]
  (15.55,-\H) -- (15.55,-4.85) -- (6.35,-4.85) -- (6.35,-\H);
\node[fill=white, rounded corners=3pt, inner sep=2pt, text=cOrange,
  font=\sffamily\ftiny\bfseries] at (10.95,-4.85)
  {\faRedo\ \ repeat while budget $B>0$ and output risk $\mathcal{R}(G)>\epsilon$};
\end{tikzpicture}}
\caption{\textbf{Overview of \method{}.} (1)~A draft trace is compiled into a
graph of atomic claims. (2)~Claims are ranked by error risk times downstream
exposure per token: $c_3$ is neither the riskiest nor the most influential
claim, but it has the largest score. (3)~A counterexample probe attacks $c_3$,
and a type-specific judge checks the attack. (4)~On failure, only $c_3$ and
its descendants are regenerated while the verified prefix is retained; on a
pass, the posterior risk of $c_3$ decreases and routing continues.}
\label{fig:overview}
\end{figure*}

We propose \method{} (\textbf{C}ounterexample-\textbf{A}ware \textbf{I}nfluence \textbf{R}outing), illustrated in Figure~\ref{fig:overview}.
The method first compiles a draft trace into a graph of atomic claims and explicit dependencies.
It then performs best-first \emph{falsification}: a probe is instructed to construct a concrete counterexample to one claim using only its declared premises.
When the attack succeeds, \method{} rolls back the refuted claim and regenerates only that claim and its descendants.
When it fails, the posterior error probability of that node decreases, allowing compute to move elsewhere.

Across four reasoning benchmarks, \method{} exceeds Graph of Verification \citep{fang2025gov} by 0.5 points of macro-average accuracy at both model scales we evaluate, while generating 14\% fewer tokens and reducing latency by about 10\%.
It is the most accurate method at every matched token budget, and with a 4$\times$ budget it already exceeds every baseline at 8$\times$.
Ablations show that error risk, influence, explicit dependencies, and counterexample probes each contribute, and that local rollback provides the efficiency gain.

Our contributions are:
(1) a training-free reasoning algorithm that couples targeted counterexample generation with influence-aware budget routing;
(2) a local rollback operator that reuses verified computation rather than restarting a trace;
(3) a submodular view of verification allocation with an approximation guarantee; and
(4) a reproducible mechanism study and an evaluation on four reasoning benchmarks.

\section{Preliminaries}
\label{sec:prelim}

\paragraph{Claim graph.}
For a problem $x$, an LLM produces a draft trace that is compiled into a directed acyclic graph $G=(V,E)$.
Each node $i\in V$ contains an atomic claim $c_i$, and $(j,i)\in E$ means that $c_i$ explicitly depends on $c_j$.
A subset $O\subseteq V$ contains answer-bearing output claims.
The compiler is prompted to split conjunctions, retain equations verbatim, and add a dependency edge only when the child cannot be justified without the parent.
The original natural-language trace is retained, so graph construction does not replace the final response.

\paragraph{Latent error and influence.}
Let $z_i\in\{0,1\}$ indicate whether claim $i$ is invalid under its stated premises, and let $p_i=P(z_i=1\mid x,G)$.
For output $o$, $\mathcal{A}(o)$ denotes its ancestors, including itself.
An invalid node can contaminate every reachable output, so we define weighted influence
\begin{equation}
I_i=\sum_{o\in O} w_o\,\mathbf{1}[i\in\mathcal{A}(o)],
\end{equation}
where $w_o$ is one for a single answer and can weight multiple answer fields.

\paragraph{Budgeted intervention.}
A probe $a_i$ challenges claim $i$, costs $d_i$ generated tokens, and returns pass, fail, or abstain.
The inference budget $B$ limits the total number of generated tokens, including those spent on compilation, probes, judges, and repairs.
The goal is not to maximize the number of verified steps, but to minimize residual output risk
\begin{equation}
\risk(G)=\sum_{o\in O}w_o\,P\!\left(\exists i\in\mathcal{A}(o):z_i=1\right).
\end{equation}

\section{\method{}}
\label{sec:method}

\subsection{Calibrated Node Risk}

\method{} obtains $\hat p_i$ from a lightweight verifier prompt that sees the problem, the claim, and its direct premises.
The verifier must predict one of four failure modes: arithmetic, invalid inference, unsupported premise, or incompatible constraint.
To reduce positional and acquiescence bias, the claim is scored together with a minimally perturbed alternative and the order is swapped.
In our experiments, the risk estimate is the mean of three order-swapped verifier calls, mapped to a probability by an isotonic calibrator fitted on held-out data (Appendix~\ref{app:implementation}).

Passing a targeted probe is evidence rather than a certificate.
Given estimated probe sensitivity $s_i=P(\mathrm{fail}\mid z_i=1)$ and false-alarm rate $f_i=P(\mathrm{fail}\mid z_i=0)$, a pass updates
\begin{equation}
\hat p_i'=
\frac{(1-s_i)\hat p_i}
{(1-s_i)\hat p_i+(1-f_i)(1-\hat p_i)}.
\label{eq:bayes}
\end{equation}
Abstentions leave the posterior unchanged.

\subsection{Counterexample Probes}

A probe is asymmetric: its sole objective is to falsify $c_i$, not to produce another full solution.
It receives the direct premises of $c_i$ and is asked for the smallest concrete assignment, derivation, execution trace, or cited constraint under which all premises hold but $c_i$ does not.
The probe output is checked by an answer-type-specific judge:
exact execution for code and arithmetic, symbolic substitution for equations, or a separately sampled entailment judge for free-form logic.
This separation is important because LLMs can confidently endorse their own earlier text \citep{weng2022large,goyal2025think}.

\subsection{Influence-Aware Routing}

The estimated marginal value of probing node $i$ is
\begin{equation}
\widehat{\Delta}_i =
\frac{\hat p_i\,s_i}{d_i}
\sum_{o:i\in\mathcal{A}(o)}
w_o
\prod_{\substack{j\in\mathcal{A}(o)\\j\neq i}}(1-\hat p_j).
\label{eq:score}
\end{equation}
This is the expected downstream risk removed per token.
The product discounts nodes whose outputs remain blocked by many other likely errors.
In practice, reachability bitsets make all influence terms cheap to update.

\subsection{Local Rollback and Repair}

When a probe returns fail, \method{} stores the counterexample, marks $i$ invalid, and computes the affected region
$D_i=\{j:i\leadsto j\}\cup\{i\}$.
Nodes outside $D_i$ are frozen.
The generator rewrites $c_i$ under its original premises while explicitly avoiding the counterexample, then regenerates descendants in topological order.
Each regenerated node must satisfy an \emph{interface contract}: it may reference only declared parents and must preserve the answer schema.
New dependencies are added to $G$ before routing continues.
This operation is analogous in spirit to counterexample-guided refinement \citep{clarke2000cegar}, but the refined object is an LLM reasoning graph rather than a program abstraction.

\begin{algorithm}[t]
\caption{\method{} inference}
\label{alg:cair}
\begin{algorithmic}[1]
\Require problem $x$, generator $M$, token budget $B$
\State $\tau\gets M.\mathrm{draft}(x)$; $G\gets\mathrm{compile}(\tau)$
\State estimate $\hat p_i,s_i,f_i,d_i$ for every $i\in V$
\While{$B>0$ and $\risk(G)>\epsilon$}
  \State $i\gets\arg\max_{j\in V}\widehat{\Delta}_j$
  \State $e\gets M.\mathrm{counterexample}(x,G,i)$
  \State $r\gets\mathrm{judge}(e,c_i,\mathrm{pa}(i))$
  \State $B\gets B-\mathrm{cost}(e,r)$
  \If{$r=\mathrm{fail}$}
    \State $G\gets\mathrm{rollback\_repair}(G,i,e,M)$
  \ElsIf{$r=\mathrm{pass}$}
    \State update $\hat p_i$ using Eq.~\ref{eq:bayes}
  \EndIf
\EndWhile
\State \Return render the answer-bearing nodes of $G$
\end{algorithmic}
\end{algorithm}

\section{Analysis}

\paragraph{Submodular verification value.}
Consider a non-adaptive, uniform-cost special case in which probing $i$ independently discovers its fault with probability $q_i=p_i s_i$.
For a selected set $S$, define expected covered output risk
\begin{equation}
F(S)=\sum_{o\in O}w_o
\left[1-\prod_{i\in S\cap\mathcal{A}(o)}(1-q_i)\right].
\label{eq:coverage}
\end{equation}

\begin{proposition}
$F$ is normalized, monotone, and submodular. Consequently, selecting $K$ probes by exact greedy marginal gain achieves at least $(1-1/e)$ of the optimal value.
\end{proposition}

\paragraph{Proof sketch.}
Normalization and monotonicity follow directly from Eq.~\ref{eq:coverage}.
For $A\subseteq B$ and $i\notin B$, the marginal contribution to output $o$ is
$w_o q_i\prod_{j\in A\cap\mathcal{A}(o)}(1-q_j)$ for $A$, and the same expression with $B$ for $B$.
Because every factor lies in $[0,1]$, the latter cannot be larger.
Summing over outputs establishes diminishing returns.
The greedy bound is the standard cardinality-constrained result.
The adaptive pass/fail policy can additionally be viewed through adaptive submodularity when probe outcomes are conditionally independent \citep{golovin2011adaptive}.

\paragraph{What the guarantee does not claim.}
Real LLM errors are correlated, graph extraction is imperfect, probe costs vary, and repair may introduce new faults.
The proposition justifies the routing primitive, not end-to-end correctness.
Equation~\ref{eq:score} is a cost-aware approximation to its marginal gain.

\paragraph{Computational cost.}
Graph compilation requires one structured generation.
With transitive reachability represented by bitsets, initial influence computation costs $O(|V||O|/w)$ machine words and each posterior update costs $O(|O|/w)$.
Generation and judging dominate wall-clock time.
Unlike full-trace resampling, repair cost scales with the affected subgraph $|D_i|$, not necessarily with $|V|$.

\section{Experiments}
\label{sec:experiments}

We evaluate \method{} at two levels.  Section~\ref{sec:mechanism} isolates the
routing mechanism on latent-fault graphs, and
Sections~\ref{sec:llm}--\ref{sec:ablation} evaluate the full method with
language models on four reasoning benchmarks.

\subsection{Controlled Mechanism Study}
\label{sec:mechanism}

\paragraph{Setup.}
We isolate routing from language-model quality using latent-fault DAGs.
Each of 20,000 graphs has 24 topologically ordered claims and six outputs.
Nodes have one to three parents; true fault rates are sampled from
$\mathrm{Beta}(1.4,8)$ and clipped to $[0.015,0.65]$.
Estimated probabilities receive Gaussian noise of standard deviation $0.65$ in logit space.
A successful probe detects a fault with probability $0.9$, and every method receives four probes.
Repairing a faulty node removes that source of contamination, while other faults remain.
All numbers in Table~\ref{tab:synthetic} are generated by the released script with seed 7.

\begin{table}[t]
\centering
\small
\begin{tabular}{lrr}
\toprule
Routing policy & Final acc. & Error recovered \\
\midrule
Random & 17.9 & 5.3 \\
Uncertainty only & 23.7 & 12.4 \\
Prior error probability & 24.0 & 12.8 \\
Influence only & 28.3 & 14.8 \\
\method{} & \textbf{29.8} & \textbf{17.4} \\
Oracle faults & 58.6 & 52.8 \\
\bottomrule
\end{tabular}
\caption{Synthetic mechanism study (\%). Initial output accuracy is 13.7\% for every policy. The oracle knows which nodes are faulty and is not a deployable baseline.}
\label{tab:synthetic}
\end{table}

\paragraph{Results.}
Neither uncertainty nor influence alone is sufficient.
\method{} recovers 5.0 points more error mass than uncertainty routing and 2.6 points more than influence routing.
The large oracle gap also shows that improved node-risk calibration is a primary opportunity.
These results validate the allocation mechanism only; they do not establish gains on natural-language benchmarks.

\begin{table*}[t]
\centering
\small
\setlength{\tabcolsep}{5pt}
\begin{tabular}{lcccccr}
\toprule
Method & GSM8K & MATH-500 & Logic & HotpotQA & Macro avg. & Tokens $\times$ \\
\midrule
Greedy CoT & \ci{92.6}{90.3}{94.9} & \ci{75.4}{71.6}{79.2} & \ci{72.8}{68.9}{76.7} & \ci{48.6}{44.2}{53.0} & \ci{72.4}{70.5}{74.3} & 1.00 \\[2pt]
Self-Consistency@8 & \ci{94.1}{92.0}{96.2} & \ci{78.8}{75.2}{82.4} & \ci{75.6}{71.8}{79.4} & \ci{50.2}{45.8}{54.6} & \ci{74.7}{72.9}{76.5} & 7.76 \\[2pt]
Self-Refine & \ci{92.8}{90.5}{95.1} & \ci{76.5}{72.8}{80.2} & \ci{73.4}{69.5}{77.3} & \ci{49.5}{45.1}{53.9} & \ci{73.1}{71.2}{74.9} & 2.45 \\[2pt]
Tree of Thoughts & \ci{93.9}{91.8}{96.0} & \ci{79.2}{75.6}{82.8} & \ci{76.8}{73.1}{80.5} & \ci{50.8}{46.4}{55.2} & \ci{75.2}{73.4}{76.9} & 4.40 \\[2pt]
Graph of Verification & \ci{94.2}{92.2}{96.2} & \ci{79.9}{76.4}{83.4} & \ci{77.5}{73.8}{81.2} & \ci{\textbf{52.0}}{47.6}{56.4} & \ci{75.9}{74.1}{77.7} & 3.90 \\[2pt]
\method{} & \ci{\textbf{94.4}}{92.4}{96.4} & \ci{\textbf{80.8}}{77.3}{84.3} & \ci{\textbf{78.6}}{75.0}{82.2} & \ci{51.7}{47.3}{56.1} & \ci{\textbf{76.4}}{74.6}{78.1} & 3.35 \\[2pt]
\midrule
Oracle lattice reachability & \ci{96.8}{95.3}{98.3} & \ci{87.6}{84.7}{90.5} & \ci{86.4}{83.4}{89.4} & \ci{63.2}{59.0}{67.4} & \ci{83.5}{82.0}{85.0} & --- \\
\bottomrule
\end{tabular}
\caption{Accuracy (\%) of Qwen2.5-14B-Instruct on four reasoning benchmarks and generated tokens relative to greedy CoT, averaged over three seeds. The macro average weights the four tasks equally, and gray brackets give problem-level bootstrap 95\% confidence intervals. The oracle row reports repair-lattice reachability, an upper bound for the methods that traverse the lattice (Graph of Verification and \method{}) rather than a deployable method.}
\label{tab:main}
\end{table*}

\begin{table}[t]
\centering
\small
\setlength{\tabcolsep}{4pt}
\begin{tabular}{llrrrr}
\toprule
Model & Method & Avg. & Ceil. & Tok. & Lat. \\
 & & acc. & & $\times$ & (s) \\
\midrule
Llama-3.1-8B & CoT & 60.8 & 74.2 & 1.00 & 2.0 \\
 & GoV & 64.2 & 74.2 & 3.90 & 8.2 \\
 & \method{} & \textbf{64.7} & 74.2 & 3.35 & 7.4 \\
\midrule
Qwen2.5-14B & CoT & 72.4 & 83.5 & 1.00 & 3.1 \\
 & GoV & 75.9 & 83.5 & 3.90 & 12.4 \\
 & \method{} & \textbf{76.4} & 83.5 & 3.35 & 11.1 \\
\bottomrule
\end{tabular}
\caption{Results across model scales. Avg.\ acc.\ is the macro-average accuracy (\%), Ceil.\ the oracle lattice reachability (\%), Tok.\ the generated tokens relative to greedy CoT, and Lat.\ the mean latency per problem on one A100 GPU with batch size 1.}
\label{tab:models}
\end{table}

\begin{figure}[t]
\centering
\includegraphics[width=\columnwidth]{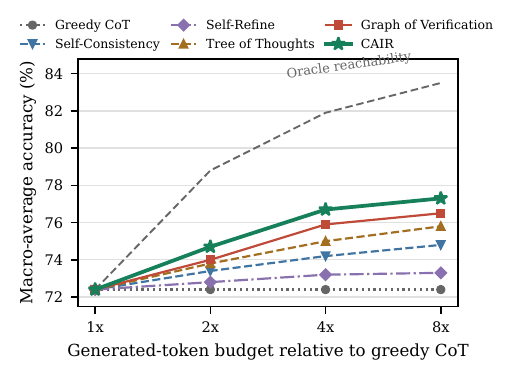}
\caption{Macro-average accuracy of Qwen2.5-14B-Instruct as the generated-token budget increases. The dashed gray line is oracle lattice reachability at each budget, counting only terminal states whose path fits within the budget (Appendix~\ref{app:lattice}).}
\label{fig:budget}
\end{figure}

\subsection{LLM Evaluation Setup}
\label{sec:llm}

\paragraph{Tasks.}
We evaluate on four 500-problem test sets: the full MATH-500 \citep{hendrycks2021measuring}, a fixed sample of the GSM8K test set \citep{cobbe2021training}, a stratified sample of the three logical-deduction subsets of BIG-Bench Hard, and a fixed sample of the HotpotQA validation split.
Exact-match accuracy is used for the first three tasks.
HotpotQA requires both the normalized answer and at least one gold supporting-fact chain.
A disjoint development set of 256 problems (64 per task, drawn from training or development splits) is used for calibrating node probabilities and estimating probe sensitivity.

\paragraph{Models and baselines.}
We evaluate two generators, Llama-3.1-8B-Instruct and Qwen2.5-14B-Instruct.
The same checkpoint serves as generator, graph compiler, counterexample proposer, and judge, which tests a training-free setting.
Baselines are greedy chain of thought, self-consistency with up to eight samples, Self-Refine with two revisions, best-first Tree of Thoughts, and Graph of Verification.
Graph of Verification uses the same compiler and claim graph as \method{}, verifies every node once in topological order, and regenerates the first failing node and its descendants; it differs from \method{} only in lacking risk- and influence-aware routing, Bayesian updates, and counterexample probes.
All methods share the checkpoint, tokenizer, initial prompt, context length, answer normalizer, seeds, and generated-token budget, and every generated token, including those of compilers, evaluators, probes, judges, and repairs, is charged to the budget (Appendix~\ref{app:baselines}).

\begin{table}[t]
\centering
\small
\begin{tabular}{lr}
\toprule
Diagnostic & Value \\
\midrule
Dependency-edge precision & 82.4 \\
Dependency-edge recall & 68.7 \\
Dependency-edge F1 & 74.9 \\
\midrule
Probe sensitivity & 58.6 \\
Probe specificity & 84.3 \\
\midrule
Successful repair after a detected fault & 57.2 \\
Mean regenerated fraction of the trace & 34.8 \\
Unnecessary rewrite rate & 12.9 \\
\midrule
Oracle lattice reachability & 83.5 \\
Post-repair reachability & 82.8 \\
Last-correct-path loss (pp) & 0.7 \\
Reachable answers found & 91.5 \\
\bottomrule
\end{tabular}
\caption{Diagnostics of \method{} on Qwen2.5-14B-Instruct (\%, except last-correct-path loss in percentage points). Graph and probe metrics are computed on a 200-problem annotated test subset (Appendix~\ref{app:annotation}).}
\label{tab:diagnostics}
\end{table}

\paragraph{Repair lattice.}
To compare graph-based methods on identical repair candidates, we construct a frozen repair lattice for each model, problem, and seed.
Its root is the initial draft and its claim graph, every active claim of a state can be targeted, and each accepted counterexample yields two repair candidates sampled at temperature $0.7$.
Paths contain at most four accepted repairs, and a lattice has at most 256 states.
\method{}, Graph of Verification, and all \method{} ablations traverse the same lattice, while self-consistency, Self-Refine, and Tree of Thoughts run their own algorithms.
\emph{Oracle lattice reachability} is the percentage of problems whose lattice contains a correct terminal state; \emph{post-repair reachability} additionally requires the path to avoid every claim that the method removed by an accepted repair; and \emph{last-correct-path loss} is their difference (Appendix~\ref{app:lattice}).

\paragraph{Implementation and statistics.}
Drafts use temperature $0.7$ and top-$p=0.95$, and compiler, verifier, and judge calls use greedy decoding.
All models are served with vLLM in BF16 on NVIDIA A100 40\,GB GPUs, one independent worker per GPU.
Accuracies are averaged over three seeds, and differences between methods are assessed with a paired stratified bootstrap over problems (10,000 resamples, 95\% percentile intervals).
Latency is measured per problem with batch size 1 after ten warm-up problems.
Appendix~\ref{app:implementation} gives the full configuration.

\subsection{Main Results}
\label{sec:main-results}

In Table~\ref{tab:main}, \method{} attains the highest macro-average accuracy, 76.4\%, compared with 75.9\% for Graph of Verification and 75.2\% for Tree of Thoughts.
It also generates 3.35$\times$ the tokens of greedy CoT, which is 14.1\% fewer than Graph of Verification, 23.9\% fewer than Tree of Thoughts, and 56.8\% fewer than self-consistency; only Self-Refine is cheaper, at 3.3 points lower accuracy.
Relative to Graph of Verification, the gain is largest on logical deduction (+1.1) and MATH-500 (+0.9), small on GSM8K (+0.2), and slightly negative on HotpotQA ($-$0.3).
Logical deduction is the setting in which a wrong intermediate constraint typically affects several descendants, which is where influence-aware routing is expected to help most.
Oracle lattice reachability averages 83.5\%, leaving 7.1 points of headroom above \method{}.

Table~\ref{tab:models} shows that the improvement is stable across model scales.
At both scales, \method{} exceeds Graph of Verification by 0.5 points of macro-average accuracy and improves over greedy CoT by 3.9 points with Llama-3.1-8B and 4.0 points with Qwen2.5-14B.
In line with its lower token use, \method{} also reduces latency relative to Graph of Verification by 9.8\% and 10.5\%, respectively.
The stronger generator leaves less headroom: the gap to oracle lattice reachability shrinks from 9.5 points with Llama-3.1-8B to 7.1 points with Qwen2.5-14B.

Figure~\ref{fig:budget} compares methods at matched generated-token budgets.
\method{} is the most accurate method at every budget above greedy decoding, leading Graph of Verification by 0.7 points at 2$\times$ and by 0.8 points at 4$\times$ and 8$\times$.
With a 2$\times$ budget, \method{} (74.7\%) nearly matches self-consistency at 8$\times$ (74.8\%), and with a 4$\times$ budget (76.7\%) it exceeds every baseline at 8$\times$.
The oracle ceiling rises faster than any method, from 78.8\% at 2$\times$ to 83.5\% at 8$\times$, which suggests that the remaining gap lies in identifying and repairing the right claims rather than in proposal coverage.

\subsection{Diagnostics}
\label{sec:diagnostics}

Table~\ref{tab:diagnostics} exposes failure modes that answer accuracy hides.
The compiled dependency edges are precise (82.4\%) but incomplete (68.7\% recall).
Because rollback only reaches descendants along compiled edges, missing edges bound which errors local repair can fix, which is consistent with the large drop of the chain-dependency ablation in Section~\ref{sec:ablation}.
Probes detect 58.6\% of faulty claims with 84.3\% specificity, and 12.9\% of rewrites turn out to be unnecessary.
When a fault is detected, repair succeeds in 57.2\% of cases while regenerating 34.8\% of the trace on average.
Repair removes the last correct path on only 0.7\% of problems, and \method{} answers 91.5\% of the problems whose lattice contains a correct answer.

\subsection{Ablation Study}
\label{sec:ablation}

\begin{table}[t]
\centering
\small
\setlength{\tabcolsep}{4pt}
\begin{tabular}{lrrrr}
\toprule
Variant & Avg. & Tok. & Path & Post. \\
 & acc. & $\times$ & loss & reach. \\
\midrule
Full \method{} & \textbf{76.4} & 3.35 & 0.7 & 82.8 \\
$-$ influence & 75.4 & 3.21 & 0.8 & 82.7 \\
$-$ node risk & 75.1 & 3.05 & 0.9 & 82.6 \\
Yes/no verifier & 75.6 & 3.18 & 1.2 & 82.3 \\
Full-trace restart & 76.2 & 4.93 & 0.3 & 83.2 \\
Chain dependencies & 74.8 & 3.25 & 2.0 & 81.5 \\
$-$ Bayesian update & 75.8 & 3.56 & 0.8 & 82.7 \\
\bottomrule
\end{tabular}
\caption{Ablations on Qwen2.5-14B-Instruct. Avg.\ acc.\ is the macro-average accuracy (\%), Tok.\ the generated tokens relative to greedy CoT, Path loss the last-correct-path loss in percentage points, and Post.\ reach.\ the post-repair reachability (\%).}
\label{tab:ablation}
\end{table}

\begin{figure}[t]
\centering
\includegraphics[width=\columnwidth]{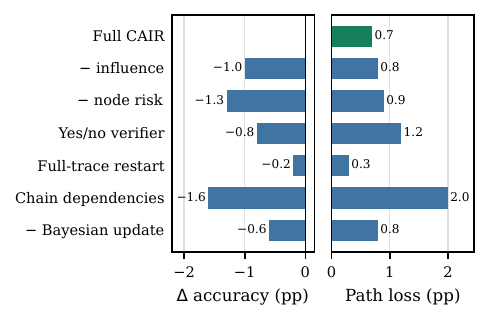}
\caption{Ablations on Qwen2.5-14B-Instruct: change in macro-average accuracy relative to full \method{} (left) and last-correct-path loss in percentage points (right).}
\label{fig:ablation}
\end{figure}

The ablations route without the influence term ($-$influence) or with uniform node risk ($-$node risk), replace counterexample probes with a direct yes/no verifier, regenerate the full trace after a failed probe instead of only $D_i$ (full-trace restart), replace the compiled DAG with a linear chain (chain dependencies), or keep the prior risk of claims that pass a probe ($-$Bayesian update).
Table~\ref{tab:ablation} and Figure~\ref{fig:ablation} show that every component contributes.
Risk and influence are complementary: removing node risk costs 1.3 points and removing influence costs 1.0 point.
Replacing explicit dependencies with a linear chain causes the largest drop (1.6 points) and the highest last-correct-path loss (2.0 points), consistent with rollback no longer being able to isolate the affected subgraph.
Replacing counterexample attacks with direct yes/no verification costs 0.8 points and raises path loss from 0.7 to 1.2 points, consistent with correlated self-endorsement.
Full-trace restart nearly preserves accuracy ($-$0.2 points) and attains the lowest path loss, but it uses 47\% more tokens, which isolates local rollback as an efficiency contribution.
Without the Bayesian update, accuracy drops by 0.6 points while token use rises by 6\%, consistent with probes revisiting claims that have already passed.

\section{Related Work}
\label{sec:related}

\paragraph{Test-time reasoning and search.}
Chain of thought \citep{wei2022chain}, least-to-most decomposition \citep{zhou2023least}, self-consistency \citep{wang2023selfconsistency}, Tree of Thoughts \citep{yao2023tree}, RAP \citep{hao2023reasoning}, and Graph of Thoughts \citep{besta2024graph} allocate additional inference compute through decomposition, sampling, or search.
Recent work studies how to scale this compute efficiently and how to refine difficult regions dynamically \citep{snell2025scaling,light2025disc}.
Other methods make the structure of reasoning explicit: SWAP plans over an entailment graph that encodes dependencies between reasoning steps \citep{xiong2025deliberate}, and MLR alternates between a high-level planner that emits structured step descriptors and a low-level executor \citep{xiong2026enhancing}.
These approaches mainly spend compute on producing more or better candidates, and they repair a failed trace by resampling it or revising it as a whole.
\method{} is complementary.
It takes a single draft as given and decides where, within its dependency structure, verification and repair tokens should be spent.

\paragraph{Verification and refinement.}
Outcome and process verifiers can rank candidate solutions or score intermediate steps \citep{cobbe2021training,lightman2024verify}.
Self-verification, Self-Refine, and Reflexion use the model's own feedback to check or revise its output \citep{weng2022large,madaan2023selfrefine,shinn2023reflexion}.
Such feedback is typically elicited by asking whether a step is correct, and models tend to endorse their own earlier text \citep{goyal2025think}.
A step-level score also does not reveal how much downstream reasoning depends on the scored step.
\method{} differs in three ways: it seeks falsifying evidence rather than endorsement, maintains a posterior after failed attacks, and restricts revision to the dependency closure of an invalid claim.

\paragraph{Graph-based verification.}
GraphReason merges steps across sampled paths and learns a graph classifier \citep{cao2023graphreason}, while Graph of Verification decomposes a single trace into a DAG and verifies nodes or blocks in topological order \citep{fang2025gov}.
Graph of Verification is our closest baseline.
It spends the same effort on every node, whereas \method{} orders probes by error risk times downstream exposure per token and stops once the estimated output risk is low.
Our distinctive focus is therefore the joint \emph{allocation-and-repair} problem, in which counterexample-triggered local rollback is coupled to an explicit, submodular allocation objective.

\paragraph{Budgeted information acquisition.}
Choosing which claim to check under a budget is an instance of adaptive information acquisition, for which greedy policies enjoy approximation guarantees under adaptive submodularity \citep{golovin2011adaptive}.
Counterexample-guided refinement applies a related idea in program verification \citep{clarke2000cegar}.
For search-augmented LLM reasoning, DeepControl regulates retrieval by estimating the marginal utility of retrieved evidence \citep{xiong2026adaptive}.
\method{} applies the same principle to verification: it spends each probe where the expected reduction in output risk per token is largest.

\section{Conclusion}

We framed test-time LLM reasoning as targeted fault localization rather than indiscriminate trace expansion.
\method{} routes a fixed budget toward claims that are both likely to be wrong and influential, attacks them with counterexamples, and locally rolls back only affected computation.
Its idealized objective is submodular, and a reproducible simulation supports the value of combining risk with influence.
On four reasoning benchmarks, \method{} attains the highest macro-average accuracy while using 14\% fewer tokens than Graph of Verification.
The diagnostics identify dependency recall and probe sensitivity as the main levers for further gains.

\section*{Limitations}

The repair scope of \method{} is determined by the compiled claim graph.
Its dependency edges are already precise (82.4\%), and improving their recall (68.7\%) would directly extend the set of errors that local rollback can reach.
Counterexample probes are most reliable when executable judges are available, as for arithmetic and code, and can be paired with external tools for open-domain reasoning.
To guard against biases shared by probe and judge, \method{} retains abstention and caps posterior confidence, and we measure the effect directly through last-correct-path loss, which remains at 0.7 points.

\bibliography{references}

\clearpage
\appendix

\section{Probe and Repair Prompts}
\label{app:prompts}

\paragraph{Counterexample probe.}
Each probe receives the following template.

\begin{scriptsize}
\begin{verbatim}
You are a falsification engine.
Do not solve the full problem.
Problem: {problem}
Direct premises: {parent_claims}
Target claim: {claim}

Find the smallest concrete counterexample where all
premises hold but the target fails. Return:
(1) assignment or derivation,
(2) mechanical check, and
(3) failure type.
After two failed attacks, return ABSTAIN.
\end{verbatim}
\end{scriptsize}

\paragraph{Repair interface.}
The repair prompt contains the invalid claim, its direct premises, the accepted counterexample, and the schemas of its children.
It prohibits changes outside the rollback region.
After regeneration, each child is rechecked for references to missing parents.
If a new cross-boundary dependency is required, the frozen node is added to the interface rather than silently rewritten.

\section{Implementation Details}
\label{app:implementation}

\paragraph{Decoding and compilation.}
Drafts use temperature $0.7$, top-$p=0.95$, and a 2,048-token limit.
Compiler, verifier, and judge calls use greedy decoding and a 768-token limit.
The compiler emits JSON nodes with \texttt{id}, \texttt{claim}, \texttt{parents}, \texttt{type}, and \texttt{answer\_bearing} fields.
Invalid JSON is retried once; a second failure falls back to a linear chain.

\paragraph{Risk and probe calibration.}
Node risk is the mean of three order-swapped contrastive verifier calls, and a held-out isotonic calibrator maps this mean to $\hat p_i$.
Probe sensitivity and specificity are calibrated on the development set: for each of its 256 problems, we select one correct claim and construct a minimally perturbed incorrect version, giving 512 claims.
We cap posterior confidence at $0.98$, stop when estimated output risk is below $0.05$, and charge all compiler, probe, judge, and repair tokens to the budget.
Reachability is maintained as 64-bit bitsets.

\paragraph{Hardware.}
All models are served with vLLM in BF16 on eight NVIDIA A100 40\,GB GPUs.
Each GPU hosts one independent model worker with tensor-parallel size 1, so no request is split across GPUs.
The vLLM version and container digest are recorded with each run.

\paragraph{Statistics.}
Reported accuracies are means over three seeds, with problem-level bootstrap 95\% intervals for each task and for the macro average.
Differences between methods are tested with a paired stratified bootstrap that treats each problem as a cluster, resamples its three seeds jointly, stratifies by task, and uses 10,000 resamples with 95\% percentile confidence intervals.

\paragraph{Latency.}
For each model and method, we first run ten complete warm-up problems and then time every test problem.
Each worker runs with batch size 1 on its own GPU.
Timing starts when the method receives the problem and ends when it outputs the final answer, so it includes compiler, probe, judge, and repair calls as well as graph operations and JSON parsing; model loading, dataset reading, and result writing are excluded.
We use a monotonic clock and synchronize the GPU after each problem.

\section{Baseline Configurations}
\label{app:baselines}

\paragraph{Shared settings.}
All methods use the same model checkpoint and revision, tokenizer, initial problem and chain-of-thought prompt, maximum context length, task-specific answer normalizer, generated-token budget, and three seeds.
Every generated token counts toward the budget, including those of compilers, evaluators, feedback, probes, judges, and repairs.

\paragraph{Chain of thought and self-consistency.}
Greedy CoT uses the shared initial draft prompt.
Self-consistency samples at most eight complete traces and takes a majority vote over normalized answers, breaking ties by the highest mean token log-probability.

\paragraph{Self-Refine.}
Self-Refine performs at most two rounds.
Each round consists of a feedback call with greedy decoding and a revision call with temperature $0.7$ and top-$p=0.95$:
\begin{small}
\begin{verbatim}
Feedback: Inspect the proposed solution and list
at most three concrete errors. Cite the affected
step. Do not rewrite the solution.

Revision: Revise the complete solution using the
feedback. Preserve steps not implicated by the
feedback and return a complete answer.
\end{verbatim}
\end{small}

\paragraph{Tree of Thoughts.}
Tree of Thoughts runs best-first search with branching factor 2, beam width 4, and a maximum depth of 16 claim steps.
The same checkpoint scores partial states with greedy decoding, and ties are broken by generation order.
Search stops when it reaches the shared token budget or finds a complete answer.

\paragraph{Graph of Verification.}
Graph of Verification uses the same compiler and claim graph as \method{}.
It verifies every node once in topological order, and the first failing node triggers local regeneration of that node and its descendants.
It uses no node-risk routing, influence scores, Bayesian updates, or counterexample prioritization.

\section{Repair Lattice and Reachability Metrics}
\label{app:lattice}

\paragraph{Lattice construction.}
We construct a separate frozen lattice for each model, problem, and seed.
\begin{itemize}
    \item The root state is the complete initial draft and its claim graph, with at most 16 claims numbered in topological order.
    \item Every active claim of a state can be a repair target.  Probes and judges use greedy decoding, so each target yields one verdict.
    \item When the judge accepts a counterexample, two repair candidates are generated at temperature $0.7$, giving a repair branching factor of 2.
    \item A path contains at most four accepted repairs, and a lattice contains at most 256 states.
    \item States are expanded breadth-first in the deterministic order (repair depth, target claim identifier, candidate index), and identical states are merged by the hash of their normalized claim graph.
    \item A state that produces a complete answer is a terminal node.
    \item Lattices are built separately for each model.  \method{}, Graph of Verification, and all \method{} ablations share the same lattice; self-consistency, Self-Refine, and Tree of Thoughts run their own algorithms.
\end{itemize}

\paragraph{Metrics.}
Let $N$ be the number of problems, $L_i$ the terminal nodes of the lattice for problem $i$, and $\operatorname{correct}(t)$ the task scorer of the main experiments applied to terminal node $t$.
Oracle lattice reachability is
\[
R_{\mathrm{oracle}}=\frac{100}{N}\sum_i
\mathbf{1}\bigl[\exists\,t\in L_i:\operatorname{correct}(t)\bigr].
\]
When the judge accepts a counterexample and a repair is committed, the following node occurrences are marked as removed: the attacked target claim, all descendants reachable from it in the current claim graph, and any repair candidate explicitly rejected by the dependency-interface check.
Probe passes, abstentions, nodes not visited within the budget, and unselected sibling branches are not removed.
With $P_i$ the occurrences removed during the run on problem $i$,
\[
\begin{aligned}
R_{\mathrm{post}}=\frac{100}{N}\sum_i
\mathbf{1}\bigl[&\exists\,t\in L_i:\operatorname{correct}(t)\\
&\land\operatorname{path}(t)\cap P_i=\varnothing\bigr],
\end{aligned}
\]
and the last-correct-path loss is $L_{\mathrm{last}}=R_{\mathrm{oracle}}-R_{\mathrm{post}}$, in percentage points.

\paragraph{Budget-restricted reachability.}
For the budget curve in Figure~\ref{fig:budget}, oracle reachability at budget $b$ counts only terminal nodes whose path, including the draft, compilation, probes, judges, and repairs, generates at most $b$ times the tokens of greedy CoT.
At $1\times$ only the initial draft is affordable, so the value equals greedy CoT accuracy.
All three quantities are averaged over the three seeds.

\section{Diagnostic Annotation}
\label{app:annotation}

\paragraph{Dependency edges.}
We sample 200 test problems, 50 per task.
Two annotators independently construct a gold claim graph for each problem, and a third annotator adjudicates disagreements.
Annotators mark missing edges rather than only judging the predicted ones.
Precision, recall, and F1 are micro-averaged over all directed edges.

\paragraph{Probe sensitivity and specificity.}
The values in Table~\ref{tab:diagnostics} are computed on the natural claims of the same 200 annotated problems, with
\[
\begin{aligned}
\text{sens.}&=P(\text{probe fails}\mid\text{claim incorrect}),\\
\text{spec.}&=P(\text{pass or abstain}\mid\text{claim correct}).
\end{aligned}
\]

\end{document}